\documentclass[journal]{IEEEtran}
\usepackage[T1]{fontenc}
\usepackage{cite}
\usepackage{amsmath,amssymb}
\usepackage{graphicx}
\usepackage{booktabs}
\usepackage{multirow}
\usepackage[inline]{enumitem}
\usepackage{siunitx}
\usepackage{url}
\usepackage[hidelinks]{hyperref}
\usepackage{orcidlink}
\graphicspath{{figures/}}
\begin{document}

\title{Data-Driven Approach to Detecting Operator Distractions in VR-Based Teleoperation}

\author{Simon~Johansson,
        Martin~L\"angkvist\,\orcidlink{0000-0002-0579-7181},
        and~Andrey~Kiselev\,\orcidlink{0000-0002-0305-3728}%
\thanks{This article builds on the first author's M.Sc.\ thesis~\cite{johansson2021ddaa}.}%
\thanks{S. Johansson was with the School of Science and Technology, \"Orebro University, SE-701~82 \"Orebro, Sweden, when this work was carried out.}%
\thanks{M. L\"angkvist and A. Kiselev are with the Centre for Applied Autonomous Sensor Systems (AASS), School of Science and Technology, \"Orebro University, SE-701~82 \"Orebro, Sweden (e-mail: \mbox{martin.langkvist@oru.se}; \mbox{andrey.kiselev@oru.se}).}%
\thanks{ORCID iDs: \href{https://orcid.org/0000-0002-0579-7181}{\mbox{0000-0002-0579-7181}} (M. L\"angkvist),\newline \href{https://orcid.org/0000-0002-0305-3728}{\mbox{0000-0002-0305-3728}} (A. Kiselev).}}

\maketitle

\begin{abstract}
Adaptive autonomy could let a robot take over when its remote operator's attention lapses, but a timely estimate of when that happens is needed. This paper investigates whether operator distractions can be detected from the behavioural signals during a robot teleoperation task. In the experiment, operators controlled a simulated UR10 arm in a pick-and-place task with a VR-based teleoperation interface. A \emph{spatial} distractor (a coloured sphere appearing around the head with a bell sound) or a \emph{cognitive} distractor (a mental-arithmetic problem shown in front of them) appeared randomly, typically every 12--18\,s (median 15.1\,s). We recorded 65.6\,min of head, eye, pupil, controller and robot-proxy data at 90\,Hz from four participants (135 spatial and 123 cognitive events). Spatial distractors produced a large orienting response in every participant, whereas cognitive distractors left the head pose still and only shifted gaze and slowed the hand. Under leave-one-participant-out evaluation, gradient-boosted trees and an LSTM detected spatial distraction with an AUROC of 0.79--0.80, and the boosted trees found 92\% of spatial events with a median latency of 1.5\,s, against a permutation baseline of 40\%. Cognitive distraction was harder (AUROC 0.70; 46\% of events against 22\%), and the head-to-target angle used in earlier model-based work performed at chance on it (AUROC 0.47). Overt distractions are thus detectable from headset signals alone, whereas covert cognitive distractions need gaze and manipulation cues.
\end{abstract}


\section{Introduction}
\IEEEPARstart{T}{eleoperated} robotic manipulators let people perform work in places that are dangerous or hard to reach, and immersive VR interfaces have made such control more intuitive by mapping the operator's hand directly onto the robot's end effector~\cite{lipton2018baxters,zhang2018deep,le2020intuitive,walker2023virtual,darvish2023teleoperation}. Performance under teleoperation, however, depends strongly on the operator's focus and attention~\cite{chen2007human}. Operators of real systems are interrupted by alarms, colleagues, radio traffic and secondary tasks, during which the robot is effectively unsupervised or neglected~\cite{crandall2002characterizing,crandall2005validating}.

Variable, adjustable, and mixed-initiative autonomy aim to bridge such lapses by changing the level of automation (LOA) at run time~\cite{parasuraman2000a,beer2014toward,crandall2001experiments,chiou2016experimental,chiou2021mixedinitiative,kim2024a,reinmund2024variable}. Shared-control schemes likewise arbitrate between the operator's command and an autonomous policy~\cite{dragan2013a,javdani2018shared,losey2018a,selvaggio2021autonomy,stoyanov2018assisted}. A missing ingredient in most of these systems is an online estimate of whether the operator is currently attending to the task. Petousakis \emph{et al.}~\cite{petousakis2020human} proposed to switch LOA when the operator's head turned away from the screen, and Maioli~\cite{maioli2020inference} proposed a model-based estimate of attention from the angle between the operator's head direction and the controlled target in VR. Such hand-crafted rules assume that losing attention means looking away. That holds for a distraction that pulls the eyes and head elsewhere, but not for one that occupies the mind while the head stays still~\cite{wickens2008multiple}. Another limitation of this approach is the need to observe the task space.

This paper asks whether different kinds of distraction can be detected purely from the data observed from the operator, such as head pose, gaze and pupil data, and the hand motions from the hand tracker or hand controllers. In this work we distinguish \emph{spatial} distractors, which demand an overt orienting response, and \emph{cognitive} distractors, which demand covert mental work. The study was first reported in an M.Sc.\ thesis~\cite{johansson2021ddaa}; here we re-analyse the data with a stricter evaluation protocol and relate the findings to the recent literature.

The contributions are as follows:
\begin{enumerate*}
    \item a VR teleoperation paradigm in which a simulated UR10 arm is controlled during a pick-and-place task while spatial and cognitive distractors are injected at controlled times, with synchronised 90-Hz logs of head, eye, pupil, controller and robot state;
    \item an event-locked characterisation of the operator's behavioural response to each distractor type, which shows that spatial and cognitive distractions leave different signatures;
    \item a comparison of a model-based attention cue against logistic regression, gradient-boosted trees and an LSTM under leave-one-participant-out evaluation, with event-level detection rates, latencies, false-alarm rates and permutation baselines; and
    \item a feature-group ablation that identifies which sensors carry the information for each distractor type, and a discussion of what this implies for adaptive-autonomy controllers.
\end{enumerate*}

The paper is organised as follows. Section~\ref{sec:related} reviews related work on adaptive autonomy, operator workload and attention, eye tracking in VR, driver distraction, and mind wandering. Section~\ref{sec:system} describes the teleoperation system, the two distractor types and the experiment. Section~\ref{sec:methods} defines the signals, the models and the evaluation. Section~\ref{sec:results} reports how the operators responded to the distractors and how well the distractions were detected. Section~\ref{sec:discussion} discusses the findings, their implications for adaptive autonomy and the limitations of the study, and Section~\ref{sec:conclusion} concludes the paper.

\section{Related Work}\label{sec:related}

Parasuraman \emph{et al.}~\cite{parasuraman2000a} framed automation as a set of types and levels, and Beer \emph{et al.}~\cite{beer2014toward} adapted the idea to robots; Kim \emph{et al.}~\cite{kim2024a} recently proposed a taxonomy that separates who decides, senses, plans and acts. Adjustable autonomy for teleoperated robots was studied early by Crandall and Goodrich~\cite{crandall2001experiments}, who also showed how to predict team performance from neglect time and interaction time~\cite{crandall2002characterizing,crandall2005validating}. In their shared-control case study, the operator's attention was loaded by an arithmetic secondary task~\cite{crandall2002characterizing}. Chiou \emph{et al.}\ compared human-initiative and mixed-initiative variable autonomy for mobile robots and found that switching to autonomy helped most when the operator was loaded by a secondary task~\cite{chiou2016experimental,chiou2021mixedinitiative}. Reinmund \emph{et al.}~\cite{reinmund2024variable} reviewed variable autonomy from a responsible-robotics perspective and named reliable estimation of the human's state as an open problem. In shared control, intent inference and arbitration dominate the literature~\cite{dragan2013a,javdani2018shared,losey2018a,selvaggio2021autonomy}; Acharya \emph{et al.}~\cite{acharya2018inference} went further and inferred user qualities such as skill and attentiveness from the control inputs.

Closest to this paper's work, Petousakis \emph{et al.}~\cite{petousakis2020human} estimated the cognitive availability of a mobile-robot operator from webcam-based head yaw and fed it to a fuzzy mixed-initiative controller. With eight participants the study found no significant performance gains, and the authors pointed to the crude attention estimate as a likely reason. Maioli~\cite{maioli2020inference} moved the idea into VR and inferred attention from the angle between head direction and the manipulated object. Bhattacharya \emph{et al.}~\cite{bhattacharya2025robot} inferred teleoperator state in multi-robot search from the robots' own movement. These approaches rest on hand-designed models of what an inattentive operator looks like; we test such a cue directly against data-driven alternatives.

Physiological workload estimation is fairly well studied~\cite{chakladar2023cognitive,skaramagkas2023review,carissoli2023mental}. In robot-assisted surgery, Zhou \emph{et al.}~\cite{zhou2020multimodal} predicted workload from EEG, EMG, heart rate, skin conductance and eye signals. In a dual-arm teleoperation study with 35 participants and an auditory $n$-back task, Odoh \emph{et al.}~\cite{odoh2024performance} found that task-performance metrics tracked workload more robustly than skin conductance, photoplethysmography or fNIRS. Tavares \emph{et al.}~\cite{tavares2023physiologically} built a physiologically attentive teleoperation interface from EEG, EDA, ECG, eye and face signals; a per-participant classifier reached about 81\% offline but about chance level when used live with six participants. Together these studies suggest that cues from the operator's own control behaviour deserve as much attention as dedicated physiological sensors, and that offline accuracy overstates online usefulness.

The use of consumer-grade eye tracking available in XR headsets for attention and workload sensing is growing~\cite{adhanom2023eye}. For the HTC Vive Pro Eye used in this paper, Schuetz and Fiehler~\cite{schuetz2022eye} reported that accuracy and precision degrade with eccentricity, and Stein \emph{et al.}~\cite{stein2021a} measured an end-to-end latency of about 80\,ms. In natural VR gaze shifts, eye, head and torso move together, with the head contributing more as the target eccentricity grows~\cite{sidenmark2019eye}. Pupil diameter rises with memory load and mental effort~\cite{kahneman1966pupil,beatty1982taskevoked,burlingham2022a}, and indices such as the LHIPA quantify this from the pupil signal~\cite{duchowski2020the}. The pupil also responds strongly to luminance, which confounds workload estimates unless it is modelled~\cite{pfleging2016a,eckert2022pupillary}; covert attention shifts to bright or dark regions change pupil size even without eye movement~\cite{brocher2018using}. Recent VR studies estimated cognitive load from pupil and fixation features in a training simulator~\cite{nasri2024exploring} and in a flight simulator~\cite{hebbar2023cognitive}.

In the automotive domain, distraction detection is well established in the literature~\cite{kashevnik2021driver}. It separates visual-manual distraction, which is visible in head and gaze, from cognitive distraction, which is not. Gjoreski \emph{et al.}~\cite{gjoreski2020machine} detected several distraction types from physiological signals, and Misra \emph{et al.}~\cite{misra2023detection} detected cognitive distraction with machine learning on eye and driving data. In conditionally automated driving, the question becomes whether the driver is ready to take over: DeepTake~\cite{pakdamanian2021deeptake} predicted takeover intention, time and quality from multimodal data, and Du \emph{et al.}~\cite{du2020predicting} predicted takeover performance from physiological and eye-tracking features. Teleoperation with variable autonomy poses the mirror image of the takeover problem: deciding when the robot should take over from a distracted human.

Detecting covert inattention from behaviour is also studied as mind-wandering detection. Bixler and D'Mello~\cite{bixler2015automatic} detected mind wandering during reading from gaze in a user-independent setting, and a recent meta-analysis summarises the accuracy reached in educational settings~\cite{bodonhelyi2027automatic}. In human--robot interaction, Del Duchetto \emph{et al.}~\cite{duchetto2020are} assessed user engagement continuously from the robot's camera, and Ravandi \emph{et al.}~\cite{ravandi2025deep} reviewed deep-learning engagement detectors. In VR training, LSTMs have classified user behaviour~\cite{li2021long} and confidence~\cite{tao2020confidence} from tracking data. Gaze is also the main cue for inferring \emph{what} an operator intends in shared control~\cite{belardinelli2024gazebased,fuchs2021gazebased,belardinelli2022intention}; our question is the complementary one of \emph{whether} the operator is attending at all.

\section{System Design and Experimental Paradigm}\label{sec:system}

\subsection{VR teleoperation interface}
In the experiment, the subjects were tasked to perform a standard pick-and-place task using a VR-based teleoperation interface.

\begin{figure}[!t]
\centering
\includegraphics[width=\columnwidth]{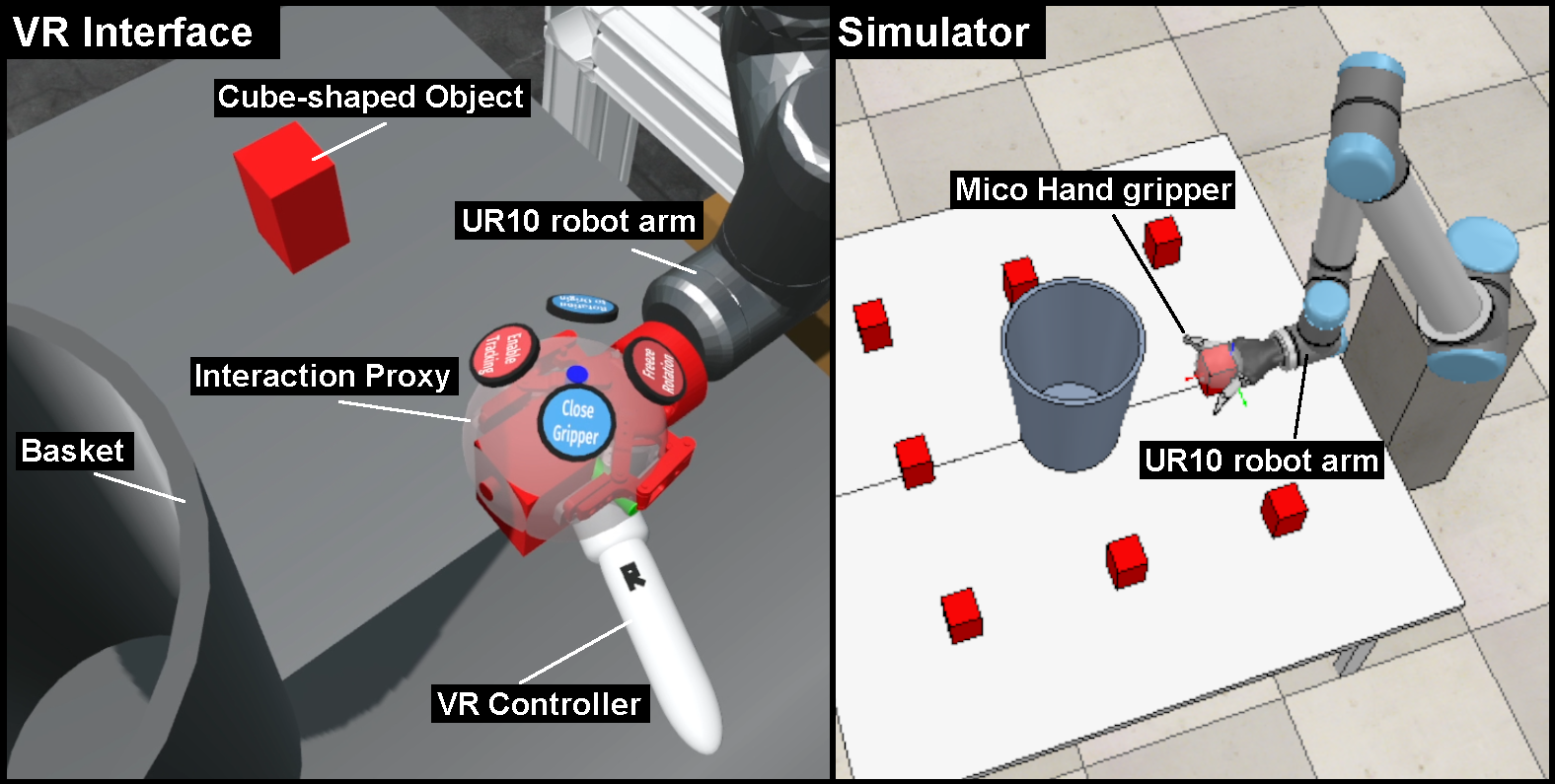}
\caption{The VR teleoperation interface. Left: the operator's view, with the simulated UR10 arm, the interaction proxy, a cube and the basket. Right: the scene in the CoppeliaSim simulator, which the operator did not see.}
\label{fig:interface}
\end{figure}

\begin{figure}[!t]
\centering
\includegraphics[width=\columnwidth]{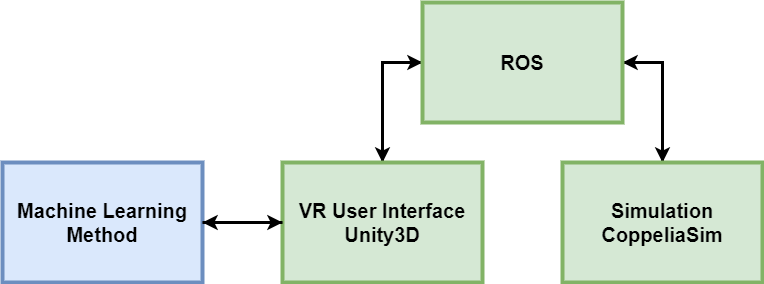}
\caption{System architecture. Unity3D renders the VR scene and logs headset, eye-tracker and controller data; CoppeliaSim simulates the UR10 arm and gripper; the two exchange proxy poses and robot state over ROS. The machine learning block is a planned extension; here, detection was done offline.}
\label{fig:architecture}
\end{figure}

The interface (Fig.~\ref{fig:interface}) was built in Unity3D for an HTC Vive Pro Eye headset with its built-in eye tracker (SRanipal SDK) and two Vive controllers. The robot was a UR10 arm with a Mico Hand gripper, simulated in CoppeliaSim with the Bullet physics engine; Unity and CoppeliaSim communicated over ROS (Fig.~\ref{fig:architecture}). The primary reason for such architecture is that the same interface is used for controlling an identical physical UR10 robot available in the lab. The quality of manipulation was not of the primary concern in this study, and therefore the simulated digital twin setup was used instead.

The operator moved an \emph{interaction proxy}, a virtual handle that served as the target of the arm's damped-least-squares (DLS) inverse kinematics, and opened and closed the gripper by pressing a virtual button on the proxy with the controller. The task was to pick up eight red cubes from a table and place them in a basket. The purpose of the interaction proxy is to de-couple the operator from the control loop.

\begin{figure}[!t]
\centering
\includegraphics[width=0.49\columnwidth]{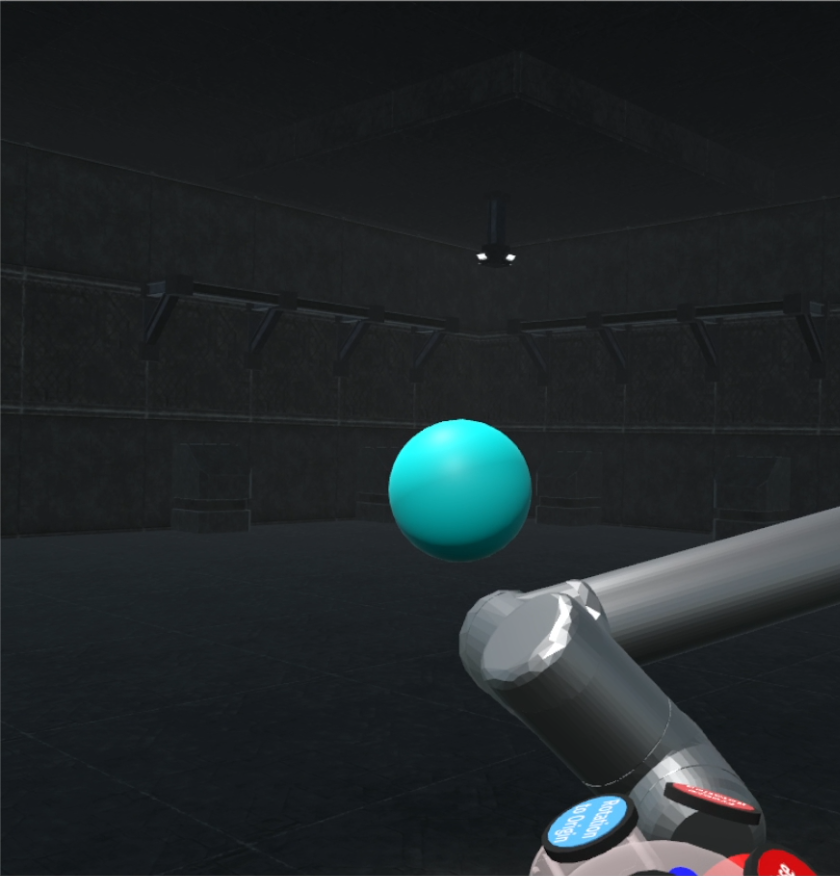}\hfill
\includegraphics[width=0.49\columnwidth]{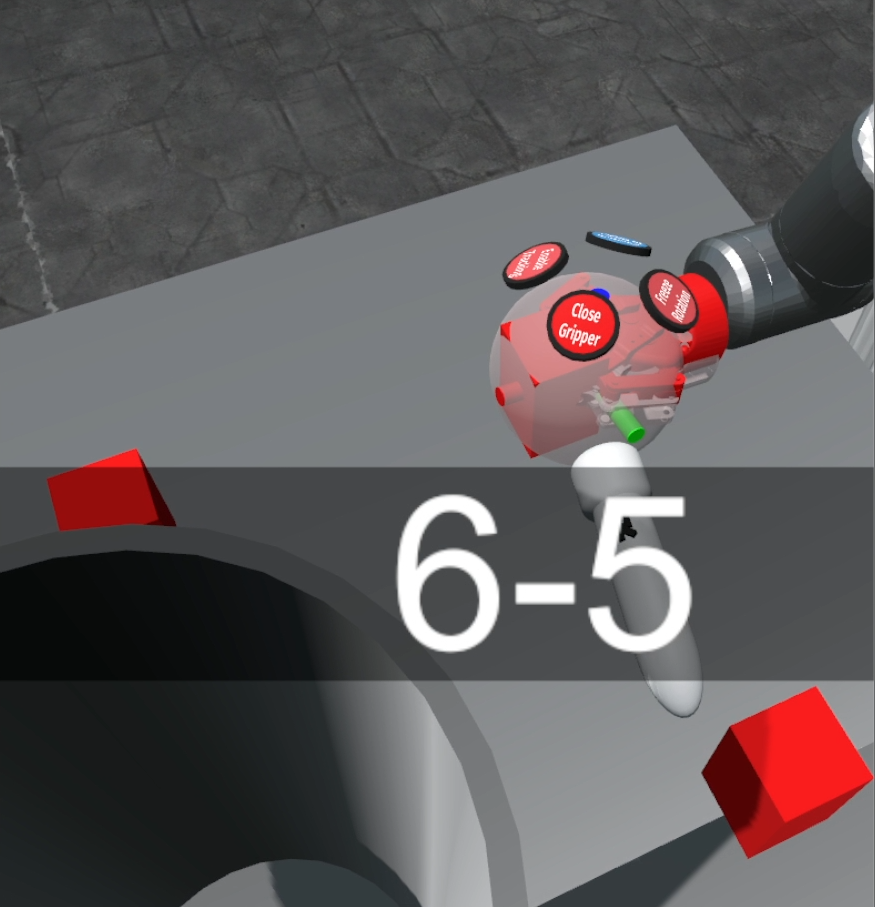}
\caption{The two distractor types as seen by the operator. Left: a spatial distractor, a coloured sphere placed at a random position around the operator's head and accompanied by a bell sound. Right: a cognitive distractor, an arithmetic problem shown semi-transparently in front of the operator.}
\label{fig:distractors}
\end{figure}

\subsection{Distractors}\label{sec:distractors}
Two distractors (Fig.~\ref{fig:distractors}) were injected while the operator worked. A \emph{spatial} distractor was a coloured sphere that appeared at a random position around the operator's head together with a bell sound. The sound was configured as 2D (non-directional) audio, so the operator had to look around to find the sphere and then name its colour aloud. A \emph{cognitive} distractor was an arithmetic equation at difficulty level~2 of the Montreal Imaging Stress Task~\cite{dedovic2005the}, displayed semi-transparently in front of the operator; the operator had to say the answer aloud. Speech recognition removed the distractor as soon as it recognised an answer, right or wrong. An unanswered distractor disappeared after 10\,s, as happened in 26 of the 258 cases. Distractors never overlapped and were presented semi-randomly: the type was chosen at random with equal probability, and the next onset followed the previous one after the full 10-s answer window plus a random wait of 2--8\,s, even if an answer had come earlier. %
From the end of one distractor to the start of the next, the median time was 11.3\,s (IQR 9.5--13.3\,s). Requiring a spoken answer made each distractor's duration a behavioural measure and ensured that the operator actually engaged with it.

The two distractor types were designed to load different resources~\cite{wickens2008multiple}. The spatial distractor demands an overt orienting response, typically a combined head and eye movement away from the workspace~\cite{sidenmark2019eye}. The cognitive distractor appears in the operator's current field of view and demands working memory rather than reorientation, a manipulation similar to the arithmetic secondary task of Crandall and Goodrich~\cite{crandall2002characterizing}.

\subsection{Participants and procedure}
Four participants (three male, one female), all students at \"Orebro University, took part on a single day. After a briefing and questionnaires, the eye tracker was calibrated and each participant practised the task without distractors. They then performed one or two runs with distractors. Two participants contributed two recorded sessions each, giving six sessions with a total duration of 65.6\,min (3.7--18.6\,min per session) and 354\,368 frames at 90\,Hz. Table~\ref{tab:sessions} summarises the sessions.

\begin{table}[!t]
\centering
\caption{Recorded sessions. Coverage is the share of session time during which a distractor of each type was shown.}
\label{tab:sessions}
\begin{tabular}{@{}lcccc@{}}
\toprule
Participant & Session & Duration (min) & \multicolumn{2}{c}{Coverage (\%)}\\
\cmidrule(l){4-5}
 & & & Spatial & Cognitive\\
\midrule
P1 & 1 & 18.6 & 13.4 & 10.2\\
P2 & 1 & 16.9 & 15.2 & 13.3\\
P3 & 1 & 11.0 & 15.2 & 13.4\\
P3 & 2 & 8.6 & 10.8 & 19.5\\
P4 & 1 & 6.8 & 22.4 & 10.7\\
P4 & 2 & 3.7 & 18.4 & 7.4\\
\midrule
Total & 6 & 65.6 & --- & ---\\
\bottomrule
\end{tabular}
\end{table}

Over all sessions, 135 spatial and 123 cognitive distractors were shown. Their median durations were 3.31\,s (IQR 2.95--4.16) and 3.23\,s (IQR 2.52--4.17). Answer accuracy at the end of each session, over up to the last ten distractors of each type (unanswered ones count as wrong), was 0.7--0.9 for spatial and 0.8--1.0 for cognitive distractors, so participants engaged with both. Task completion ranged from one to all eight cubes placed; all eight were placed in the three shortest sessions.

\section{Methods}\label{sec:methods}

\subsection{Per-frame signals}
From the logged data streams we derived ten per-frame signals. Head angular speed (deg/s) and head linear speed (m/s) came from the headset pose. The head--proxy angle is the angle between the head's forward vector and the direction from the head to the interaction proxy; it is the model-based attention cue of earlier work~\cite{maioli2020inference,petousakis2020human}. The gaze--proxy angle is the corresponding angle for the combined gaze ray, gaze angular speed is the angular speed of that ray in world coordinates, and gaze eccentricity is the angle between gaze and head direction. Pupil size was the mean of the valid left and right pupil diameters, z-scored within each session; an eye-invalid flag marked frames where neither eye was tracked. Proxy speed and hand speed (the larger of the two controller speeds) describe manipulation. The proxy is the operator's own control input: the operator moves it with the hand-held controllers, and neither the robot nor the task objects reposition it. No signal uses the position of the robot, the cubes or the basket, so all ten signals come from the operator.

\subsection{Windowing and labels}
We formed a feature vector every 0.5\,s and labelled it with the distractor state at the window's end: working, spatial or cognitive. For each signal we computed the mean, standard deviation and maximum over the preceding 1\,s and 4\,s, plus the change in mean pupil size between the last 1\,s and the preceding 3\,s, giving 61 features. This produced 7\,819 windows (5\,643 working, 1\,182 spatial, 994 cognitive). We studied three binary tasks (spatial versus working, cognitive versus working, and any distractor versus working) and one three-class task.

\subsection{Models}
We compared four detectors of increasing flexibility.
\begin{itemize}
\item \emph{Angle rule}: the mean head--proxy angle over the last 1\,s, used as a score; this is the model-based cue of~\cite{maioli2020inference}.
\item \emph{Logistic regression} (LR) on standardised features, with L2 regularisation ($C=0.1$) and class-balanced weights.
\item \emph{Gradient-boosted trees} (GBT; histogram-based, 200 iterations, learning rate 0.05, 15 leaves, class-balanced).
\item \emph{LSTM}~\cite{hochreiter1997long}: one layer of 32 units with dropout 0.2 on 4-s sequences of the ten per-frame signals resampled to 10\,Hz, trained for 25 epochs with Adam (learning rate $10^{-3}$, weight decay $10^{-4}$) and a positive-class weight. This mirrors the architecture of the original thesis~\cite{johansson2021ddaa} and of related VR work~\cite{tao2020confidence,li2021long}.
\end{itemize}

\subsection{Evaluation}
All models were evaluated with leave-one-participant-out (LOPO) cross-validation, so that no data from the test participant was used for training, normalisation or threshold selection~\cite{saeb2017the}. The one exception is pupil size, which was z-scored over the whole session also for the test participant. %
At the window level, we report the area under the ROC curve (AUROC), balanced accuracy and F1, with the decision threshold chosen on the training participants by Youden's index. We report mean and standard deviation over the four folds.

Because an adaptive-autonomy controller acts on events rather than windows, we also scored detection at the event level. After smoothing the score over three consecutive windows, an event counted as detected if the thresholded output fired between the distractor's onset and 1\,s after its offset; latency is the time from onset to the first detection. False alarms were counted per minute of working time, excluding the 2\,s after each distractor offset. To test whether detection rates exceed what a detector with the same firing rate would reach by chance, we circularly shifted each session's output relative to its labels 200 times and recomputed the detection rate.

Finally, to describe how operators responded to each distractor, we compared the mean of each per-frame signal in the 2\,s before onset with that in the window 0.5--2.5\,s after onset, using Wilcoxon signed-rank tests over events with Holm correction across signals, and counted in how many participants the median change had the same sign.

\section{Results}\label{sec:results}

\subsection{Behavioural signatures of distraction}
\begin{figure*}[!t]
\centering
\includegraphics[width=\textwidth]{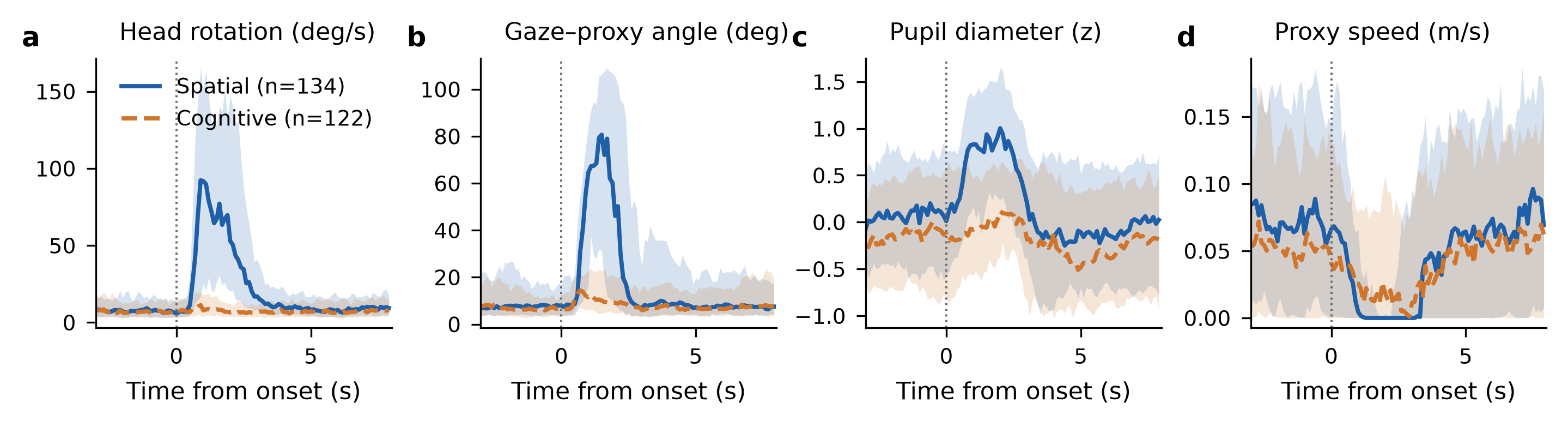}
\caption{Event-locked operator responses. (a) Head angular speed, (b) gaze--proxy angle, (c) session-normalised pupil diameter and (d) proxy speed, aligned to distractor onset ($t=0$). Lines: across-event median; bands: interquartile range; spatial ($n=134$) and cognitive ($n=122$) distractors from all six sessions. Spatial distractors cause large head and gaze reorientation and a stop in proxy motion; cognitive distractors cause only a modest gaze shift and a slowing of the hand.}
\label{fig:eventlocked}
\end{figure*}

Fig.~\ref{fig:eventlocked} and Table~\ref{tab:eventlocked} show the operators' responses aligned to distractor onset. As expected, spatial distractors triggered a large orienting response in all four participants: within about a second, head angular speed rose from a median of 10 to 89\,deg/s, the head turned away from the proxy (head--proxy angle from 15$^\circ$ to 44$^\circ$), gaze moved further still (gaze--proxy angle from 8$^\circ$ to 54$^\circ$) and the operator nearly stopped moving the proxy (0.096 to 0.017\,m/s). Pupil size also increased (0.11 to 0.78 session SD), but this may reflect the change in scene luminance as the operator looked away rather than effort (Section~\ref{sec:discussion}).

Cognitive distractors left the head almost still: head angular speed, head--proxy angle and head linear speed did not change significantly (Holm-corrected $p=1$). What changed was gaze and manipulation. The gaze--proxy angle rose from 6.8$^\circ$ to 12.0$^\circ$ and gaze angular speed from 46 to 63\,deg/s, consistent with reading the equation, and both proxy speed and hand speed dropped, in all four participants. The pupil response was small and not significant after correction ($p=0.17$).

\begin{table*}[!t]
\centering
\caption{Operator responses to distractors: the mean of each signal before ($-2$ to 0\,s) and after (0.5 to 2.5\,s) distractor onset, given as the median over events. $p$: Wilcoxon signed-rank, Holm-corrected; Same: participants (of 4) whose median change has the overall sign.}
\label{tab:eventlocked}
\setlength{\tabcolsep}{6pt}
\begin{tabular}{@{}lrrcc rrcc@{}}
\toprule
 & \multicolumn{4}{c}{Spatial ($n=134$)} & \multicolumn{4}{c}{Cognitive ($n=122$)}\\
\cmidrule(lr){2-5}\cmidrule(l){6-9}
Signal & Pre & Post & $p$ & Same & Pre & Post & $p$ & Same\\
\midrule
Head ang.\ speed (deg/s) & 9.7 & 88.9 & $<$.001 & 4 & 8.3 & 10.0 & 1.00 & 2\\
Head--proxy angle (deg) & 14.8 & 44.2 & $<$.001 & 4 & 13.4 & 13.7 & 1.00 & 3\\
Gaze--proxy angle (deg) & 8.4 & 53.9 & $<$.001 & 4 & 6.8 & 12.0 & $<$.001 & 4\\
Gaze ang.\ speed (deg/s) & 55.1 & 169.2 & $<$.001 & 4 & 45.6 & 62.9 & $<$.001 & 4\\
Gaze eccentricity (deg) & 11.4 & 27.2 & $<$.001 & 4 & 11.2 & 9.7 & .037 & 3\\
Pupil size (z) & 0.11 & 0.78 & $<$.001 & 4 & $-0.08$ & $-0.07$ & .17 & 3\\
Proxy speed (m/s) & .096 & .017 & $<$.001 & 4 & .073 & .045 & $<$.001 & 4\\
Hand speed (m/s) & .180 & .222 & .001 & 4 & .161 & .122 & .003 & 4\\
Head lin.\ speed (m/s) & .062 & .209 & $<$.001 & 4 & .056 & .050 & 1.00 & 2\\
\bottomrule
\end{tabular}
\end{table*}

\subsection{Window-level detection}
\begin{figure}[!t]
\centering
\includegraphics[width=\columnwidth]{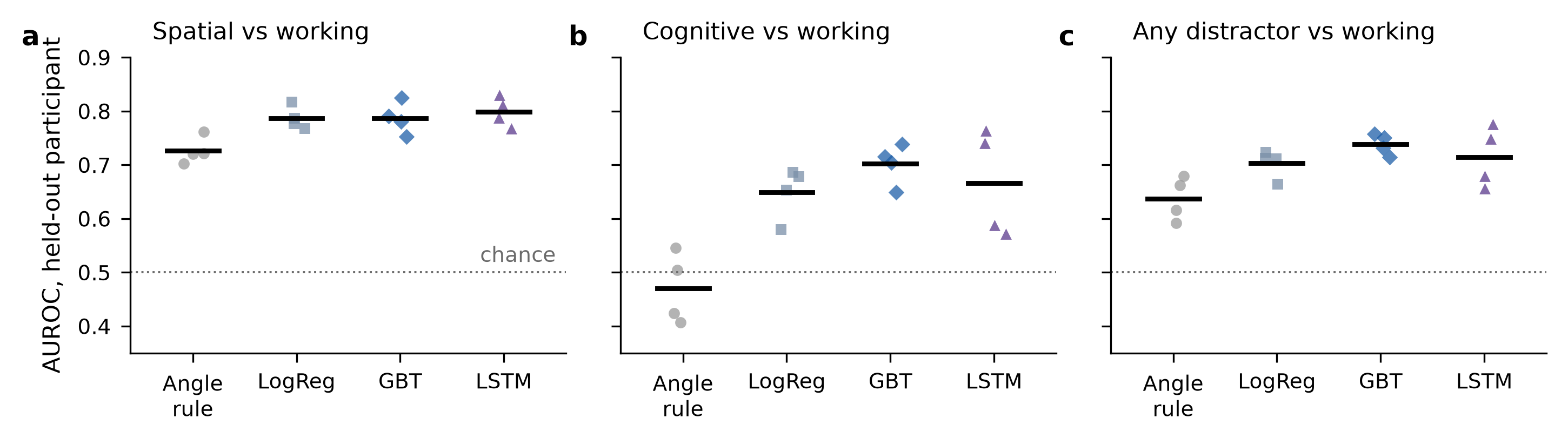}
\caption{Window-level AUROC under leave-one-participant-out evaluation. (a) Spatial, (b) cognitive and (c) any distractor versus working. Horizontal bars: mean over the four held-out participants; markers: individual participants. The dotted line marks chance (0.5).}
\label{fig:auroc}
\end{figure}

Table~\ref{tab:window} and Fig.~\ref{fig:auroc} summarise LOPO performance. Spatial distraction was detected with an AUROC of 0.79--0.80 by all learned models; the angle rule reached 0.73. For cognitive distraction, the angle rule was at chance (AUROC 0.47), while GBT reached 0.70 and the LSTM 0.67. When the two types were pooled, GBT was best (0.74). Repeating LSTM training with three seeds changed its AUROC by at most 0.016 (spatial 0.783--0.799, cognitive 0.666--0.673, any 0.715--0.719), so the differences between the LSTM and GBT are within the variation across participants. Leaving out the windows affected by the one tracking freeze (Section~\ref{sec:distractors}) changed the AUROC of LR and GBT by less than 0.01.

\begin{table}[!t]
\centering
\caption{Window-level LOPO results, mean $\pm$ SD over four held-out participants. BAcc: balanced accuracy.}
\label{tab:window}
\setlength{\tabcolsep}{4pt}
\begin{tabular}{@{}llccc@{}}
\toprule
Task & Model & AUROC & BAcc & F1\\
\midrule
\multirow{4}{*}{Spatial} & Angle rule & $0.727\pm0.025$ & 0.664 & 0.443\\
 & LR & $0.787\pm0.021$ & 0.742 & 0.552\\
 & GBT & $0.787\pm0.030$ & 0.747 & 0.587\\
 & LSTM & $\mathbf{0.799}\pm0.027$ & 0.753 & 0.571\\
\midrule
\multirow{4}{*}{Cognitive} & Angle rule & $0.470\pm0.066$ & 0.476 & 0.198\\
 & LR & $0.649\pm0.049$ & 0.598 & 0.302\\
 & GBT & $\mathbf{0.702}\pm0.038$ & 0.602 & 0.317\\
 & LSTM & $0.666\pm0.100$ & 0.633 & 0.345\\
\midrule
\multirow{4}{*}{Any} & Angle rule & $0.637\pm0.040$ & 0.600 & 0.409\\
 & LR & $0.703\pm0.026$ & 0.648 & 0.493\\
 & GBT & $\mathbf{0.738}\pm0.019$ & 0.680 & 0.538\\
 & LSTM & $0.715\pm0.056$ & 0.684 & 0.542\\
\bottomrule
\end{tabular}
\end{table}

\subsection{Feature contributions to the results}
Table~\ref{tab:ablation} reports GBT trained on one feature group at a time. For spatial distraction, head features and gaze features alone each reached an AUROC of 0.76, close to the full model. For cognitive distraction no single group came close to the full model: hand features (0.64) and gaze features (0.62) carried most information, head features were near chance (0.55) and pupil features were at chance (0.53). Removing the pupil features cost little in any task (all-but-pupil versus all: 0.778 vs.\ 0.787 spatial, 0.691 vs.\ 0.702 cognitive), which suggests that the system does not depend on the luminance-sensitive pupil signal.

\begin{table}[!t]
\centering
\caption{GBT feature-group ablation: LOPO AUROC (mean over participants).}
\label{tab:ablation}
\begin{tabular}{@{}lccc@{}}
\toprule
Features & Spatial & Cognitive & Any\\
\midrule
Head only & 0.761 & 0.554 & 0.654\\
Gaze only & 0.761 & 0.619 & 0.680\\
Pupil only & 0.707 & 0.532 & 0.623\\
Hand and proxy only & 0.616 & 0.635 & 0.632\\
All but pupil & 0.778 & 0.691 & 0.726\\
All & 0.787 & 0.702 & 0.738\\
\bottomrule
\end{tabular}
\end{table}

\subsection{Event-level detection}
\begin{figure*}[!t]
\centering
\includegraphics[width=\textwidth]{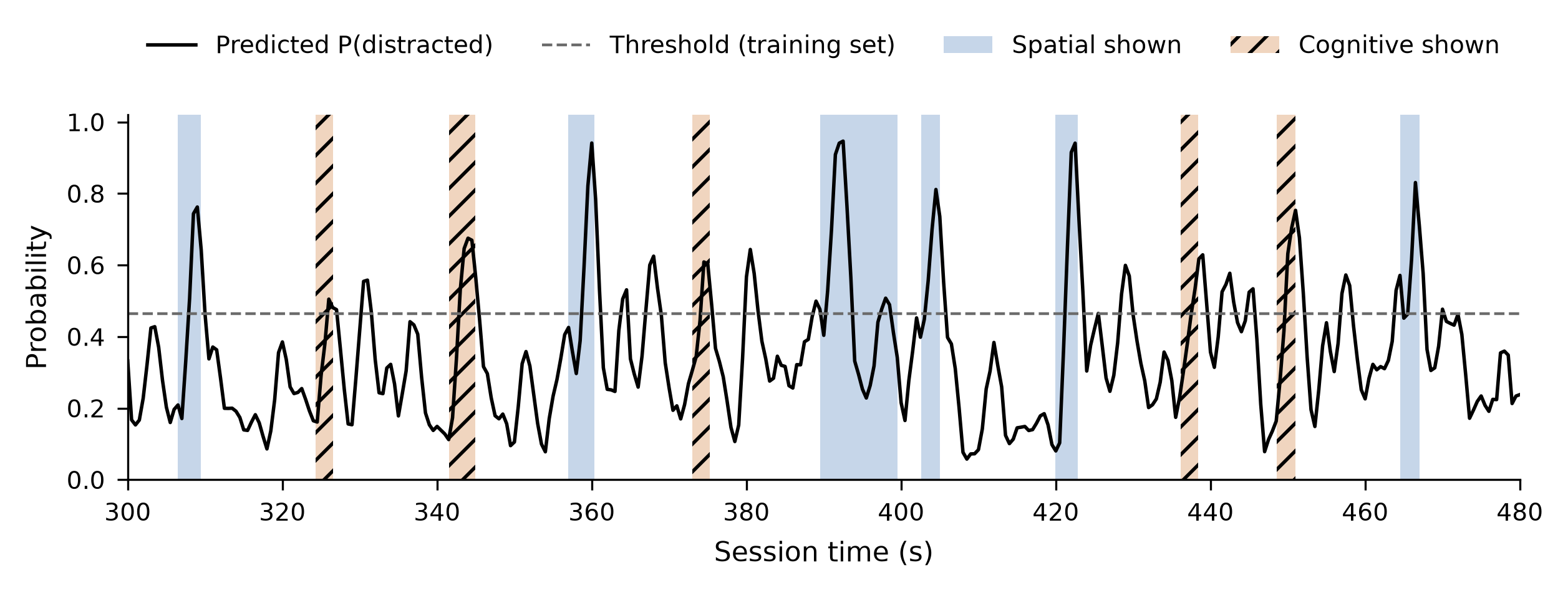}
\caption{Output of the any-distractor GBT detector for a held-out participant over 3\,min of one session. Blue spans: spatial distractors shown; hatched spans: cognitive distractors shown. The line is the predicted probability of distraction and the dashed line the threshold chosen on the training participants. Spatial distractors produce sharp, high scores; cognitive ones produce weaker and later responses.}
\label{fig:timeline}
\end{figure*}

Table~\ref{tab:event} gives event-level results for GBT, and Fig.~\ref{fig:timeline} shows its output in one session. A detector trained for spatial distraction found 92\% of spatial events (85--97\% per participant) with a median latency of 1.49\,s (IQR 1.18--1.77) at 1.5 false alarms per minute of working time. The circular-shift baseline found 40\% (95th percentile 45\%; $p=0.005$). A detector trained for cognitive distraction found 46\% of cognitive events (31--65\% per participant), with a median latency of 1.99\,s and 2.0 false alarms per minute, against a baseline of 22\% (95th percentile 27\%; $p=0.005$). A detector trained on either type found 97\% of spatial and 81\% of cognitive events, but at 5.8 false alarms per minute.

\begin{table}[!t]
\centering
\caption{Event-level detection by GBT (LOPO). Detection: share of events detected between onset and 1\,s after offset; Null: mean of 200 circular-shift permutations (all $p=0.005$); FA: false alarms per minute of working time.}
\label{tab:event}
\setlength{\tabcolsep}{3pt}
\begin{tabular}{@{}llccccc@{}}
\toprule
Detector & Events & $n$ & Detection & Null & Latency (s) & FA/min\\
\midrule
Spatial & spatial & 135 & 0.92 & 0.40 & 1.49 & 1.5\\
Cognitive & cognitive & 123 & 0.46 & 0.22 & 1.99 & 2.0\\
Any & spatial & 135 & 0.97 & \multirow{2}{*}{0.69$^\dagger$} & 1.26 & \multirow{2}{*}{5.8}\\
Any & cognitive & 123 & 0.81 &  & 1.66 & \\
\bottomrule
\multicolumn{7}{@{}l}{\footnotesize $^\dagger$Pooled over both event types; observed pooled detection 0.90.}
\end{tabular}
\end{table}

\subsection{Three-class detection}
Distinguishing working, spatial and cognitive states in one model gave a balanced accuracy of $0.565\pm0.027$ (chance 0.33; per participant 0.53--0.59). Working windows were recognised well (84\%), spatial windows moderately (56\%, with 40\% mistaken for working) and cognitive windows poorly (27\%, with 67\% mistaken for working). Spatial and cognitive distractions were rarely confused with each other (4--6\%), which confirms that they produce distinct signatures, but cognitive distraction is often indistinguishable from ordinary work.

\section{Discussion}\label{sec:discussion}

The results demonstrate that the two distractor types behave as their design intended. A spatial distractor forces the operator to move, pulls the head and eyes away from the workspace, and every signal that measures orientation away from the proxy responds strongly and consistently across participants. Such distraction is easy to detect: a few head and gaze features find more than 90\% of events within about 1.5\,s. A cognitive distractor, on the contrary, presented where the operator is already looking, produces no head movement. Its traces are smaller: a small gaze shift and faster saccades as the operator reads the problem, and a slowing of the hand, i.e., the operator neglects the manipulation while computing the answer. These cues allowed detection of roughly half of all cognitive events at a rate twice that of chance. The distinction mirrors the visual-manual versus cognitive split in driver-distraction research~\cite{kashevnik2021driver,misra2023detection} and the multiple-resource view of attention~\cite{wickens2008multiple}.

Looking at the model-based versus data-driven approaches, the head--proxy angle was a reasonable spatial-distraction detector (AUROC 0.73) but failed entirely for cognitive distraction (0.47). Controllers that switch autonomy on head orientation alone, as in~\cite{petousakis2020human,maioli2020inference}, will therefore miss a whole class of attention lapses. Learned models improved on the angle rule mainly by combining gaze and manipulation features: hand and proxy motion alone matched or beat head features for cognitive distraction. This agrees with Odoh \emph{et al.}~\cite{odoh2024performance}, who found task-performance metrics to be the most robust workload indicator in teleoperation, and suggests that the robot's own command stream is an informative and readily available sensor. A risk of hand features is that they also drop during legitimate pauses, e.g., while the operator plans the next grasp; our false-alarm rates partly reflect this. The LSTM, which saw only the raw signals, performed on par with GBT on engineered features. With four participants we cannot tell whether a larger recurrent model would gain more from more data.%

When it comes to practical applications, a detector that fires about 1.5\,s after a spatial distractor appears is fast relative to the 3.3-s median distractor duration, so a variable-autonomy controller could hold the robot or switch to an autonomous behaviour for most of the lapse. At 1.5 false alarms per minute, however, unnecessary switches would be frequent; in practice, the detector output should feed a controller that weighs the cost of a missed lapse against that of an unwanted intervention, for example by gently increasing assistance~\cite{dragan2013a,stoyanov2018assisted} rather than by a hard switch. For cognitive distraction, the present detection rate is too low for safety-critical use, but even a partial estimate could inform mixed-initiative arbitration~\cite{chiou2021mixedinitiative} or a takeover-readiness estimate in the spirit of DeepTake~\cite{pakdamanian2021deeptake}.

The study has important limitations. First, only four participants took part, two of them in two sessions, and all on one day; the LOPO estimates therefore have large uncertainty, and a confirmatory study with more participants is needed. Second, the robot was simulated and the task was a single pick-and-place scenario. The robotic manipulation was not the focus of this paper, however, knowing that the experiment is done with a simulated robot might affect how subjects perceive the task. Third, both distractors required a spoken answer, so part of what the detector learns may be the act of speaking or of pausing to speak rather than distraction as such; a future design should include silent distractors. Fourth, the pupil increase after spatial distractors probably reflects luminance changes as the operator looked away, not mental effort~\cite{pfleging2016a,eckert2022pupillary}; we found that omitting pupil features costs little, but a luminance-corrected pupil signal might reveal effort-related responses to cognitive distractors that we could not detect~\cite{burlingham2022a,duchowski2020the}. Fifth, labels come from the moment a distractor was displayed and hidden, not from when the operator's attention actually shifted, and the eye tracker adds its own latency of about 80\,ms~\cite{stein2021a}; this blurs the window labels around transitions. Finally, distractors were frequent and regular (typically every 12--18\,s), so operators may have learned to expect them, which differs from the rare, unpredictable interruptions of real operation.

\section{Conclusion}\label{sec:conclusion}
We studied whether spatial and cognitive distractions of a VR teleoperator can be detected from the signals available with a consumer-grade VR headset with eye tracking. Spatial distractions produce a large, consistent head and gaze reorientation and can be detected for unseen operators with an AUROC of about 0.8, finding more than 90\% of events within about 1.5\,s. Cognitive distractions leave the head still and can be observed only through small gaze changes and slowed manipulation; they were detected in about half of the cases. Future work should confirm these findings with more participants and a real robot, use silent and less predictable distractors, correct the pupil signal for luminance, and close the loop by feeding the detector into an adaptive-autonomy controller.

\bibliographystyle{IEEEtran}
\bibliography{refs}

\end{document}